\documentclass[10pt,twocolumn,letterpaper]{article}

\usepackage{booktabs}
\usepackage{multirow}
\usepackage{tabularx}
\usepackage[table]{xcolor}
\usepackage[pagenumbers]{cvpr}
\usepackage{float}
\usepackage{placeins}

\usepackage{microtype} 

\usepackage{tabularx}
\usepackage{colortbl}

\usepackage{multirow}
\definecolor{oursbg}{RGB}{235,235,255}

\newcolumntype{Y}{>{\centering\arraybackslash}X}

\usepackage{bm}
\newif\ifrevisionmark
\revisionmarkfalse
\newcommand{\Revision}[1]{\ifrevisionmark{\color{red}#1}\else#1\fi}
\newif\ifnewrevisionmark
\newrevisionmarkfalse
\newcommand{\NewRevision}[1]{\ifnewrevisionmark{\color{red}#1}\else#1\fi}

\revisionmarkfalse
\newrevisionmarkfalse

\definecolor{linkblue}{rgb}{0.21,0.49,0.74}
\usepackage[breaklinks,colorlinks,allcolors=linkblue]{hyperref}

\title{One Set, Every Step: Horizon-Resolved Token Pruning for Vision-Language-Action Models}

\author{%
    Jing Li, Rongxing Ding, Xudong Wang, Lu Jin, Xiangbo Shu}

\begin{document}
\maketitle
\begin{abstract}
	Action-chunk vision-language-action (VLA) models predict multiple future actions per inference, yet dense visual tokens remain costly during closed-loop control. Existing pruning methods typically select a shared token set based on global or aggregate relevance, overlooking individual future steps. Our analysis shows that visual relevance is highly similar across nearby steps but becomes less similar as the step gap grows, while global rankings miss some step-specific high-relevance tokens. To address this gap, we introduce \textbf{HorizonPrune}, a training-free, horizon-resolved visual token pruning framework combining future-step coverage selection with visual evidence maintenance. Specifically, \textbf{Future-Action Coverage Selection (FAC)} retains a globally important core and greedily selects complementary tokens to reduce step-wise coverage deficits under a fixed budget. To support this selection, \textbf{Risk-Guided Candidate Refresh (RGCR)} mitigates premature candidate loss through risk-triggered dense keyframe propagation while enabling earlier pruning during stable low-risk periods. \textbf{Cross-Frame Evidence Revalidation (CFER)} further matches historical compensation evidence to current-frame tokens, temporarily protecting matched candidates for FAC revalidation. On LIBERO, HorizonPrune incurs 5.44\,ms of pruning overhead while reducing LLM-and-control latency by 40.90\,ms. Across LIBERO and SimplerEnv, HorizonPrune improves average success rates with $1.47\times$ and $1.45\times$ inference speedups, respectively, while reducing Transformer-backbone FLOPs to 30\% of the unpruned models. Real-world evaluation further shows a $1.62\times$ policy inference speedup with comparable task success.
\end{abstract}

\section{Introduction}
\label{sec:intro}

Vision-language-action (VLA) models map visual observations and language instructions to robot actions, supporting general-purpose robotic manipulation~\cite{rt1,rt2,octo,openvla,
	three_d_vla,rdt1b,cogact,pi0}. Action-chunk VLAs predict multiple future actions in a single inference, reducing repeated model calls~\cite{pi0,openvlaoft,
	rdt1b,cogact,pi05,pdvla}. However, processing dense visual tokens in the multimodal Transformer backbones remains computationally expensive during closed-loop control. Visual token pruning offers a way to reduce this cost while preserving action-relevant information~\cite{efficientvla,specprune,
	vlapruner,actprune,apsvla,vlaacl}.

\begin{figure}[t]
	\centering
	\includegraphics[width=\columnwidth]{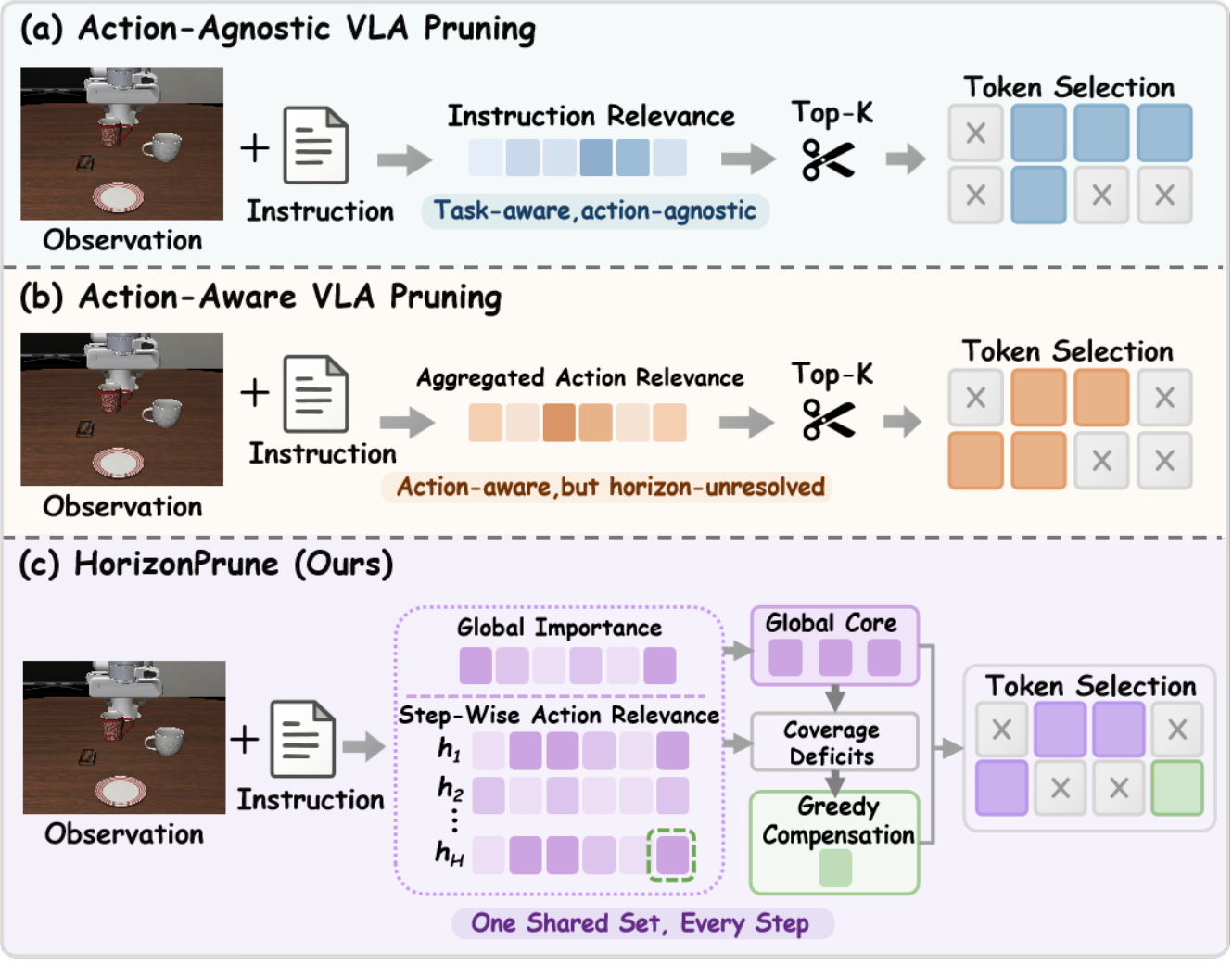}
	\caption{Motivation for horizon-resolved visual token pruning
		in action-chunk VLAs. (a) Action-agnostic pruning selects
		visual tokens without explicitly considering future
		action-step relevance. (b) Action-aware pruning incorporates
		action-related cues but does not explicitly optimize
		future-step coverage. (c) Our HorizonPrune combines a global token core with step-wise coverage compensation
		to construct a shared retained set under a fixed token budget.}
	\label{fig:motivation}
    \vspace{-3pt}
\end{figure}

Existing visual token pruning methods differ in whether action information guides token selection. (i) \textbf{Action-Agnostic Pruning.} These methods select tokens using visual saliency, vision-language attention, task relevance, or feature diversity~\cite{fastv,sparsevlm,divprune,atpllava,
	feather,coverpruner,efficientvla} (Fig.~\ref{fig:motivation}(a)), without explicitly considering the relevance of individual future action steps. (ii) \textbf{Action-Aware Pruning.} These methods incorporate action relevance, motion cues, or action-level supervision~\cite{vlapruner,vlaadp,specprune,
	saprune,actprune,vlaacl,apsvla} (Fig.~\ref{fig:motivation}(b)), improving the alignment of retained visual tokens with action generation. However, existing action-aware methods do not explicitly balance visual relevance coverage across future steps under a shared token budget. Consequently, selection based on aggregate relevance may favor globally important tokens while overlooking those particularly relevant to individual future steps.

\begin{figure*}[t]
	\centering
	\includegraphics[width=\textwidth]{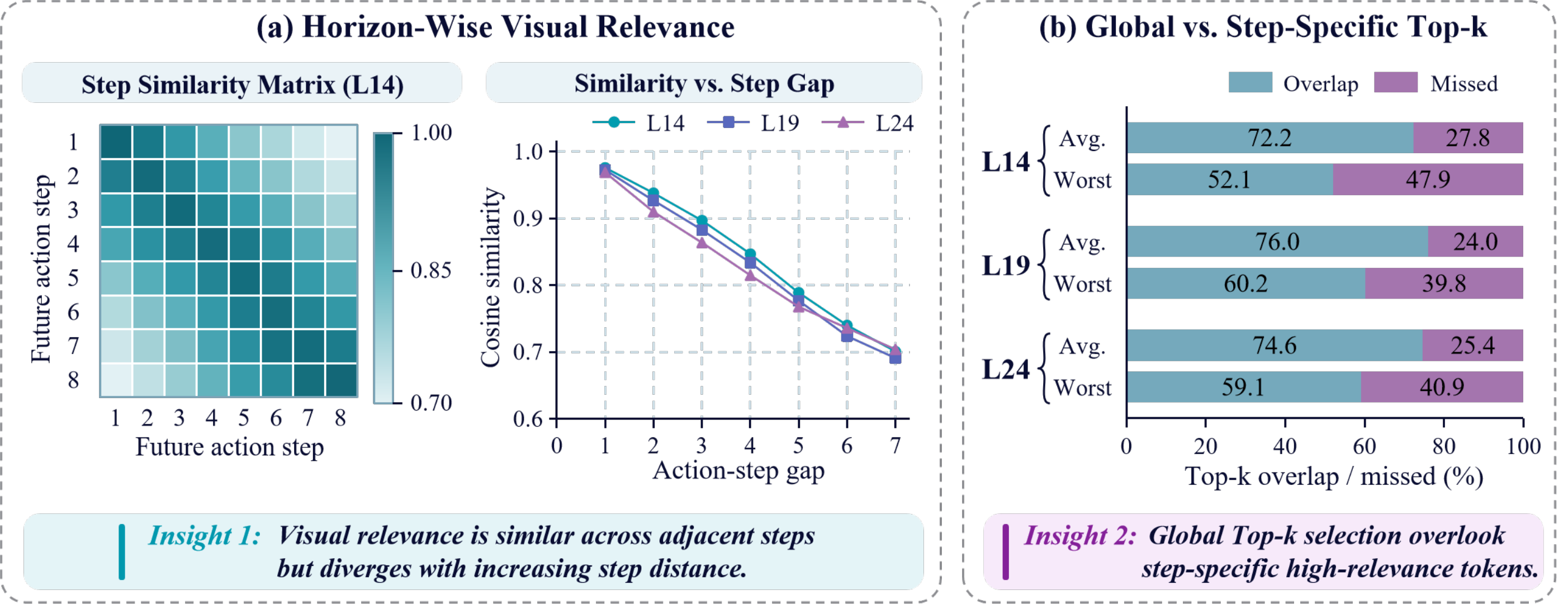}
	\caption{Two insights into horizon-wise visual relevance
		in action-chunk VLAs. (a) Visual relevance is shared
		across future steps, but cosine similarity decreases
		with increasing action-step gap. (b) Average and worst-step overlap between global and step-specific Top-$k$ token sets, showing that global selection
		may overlook tokens highly relevant to individual
		future steps.}
	\label{fig:horizon_analysis}
    \vspace{-10pt}
\end{figure*}

This raises a key question: \textbf{can a globally selected visual token set adequately preserve the visual evidence needed by individual future action steps?} To investigate, we use action-to-visual attention~\cite{dtp,deepvisionvla} as a proxy for step-wise visual relevance for the eight future steps predicted by unpruned OpenVLA-OFT~\cite{openvlaoft} across all four LIBERO~\cite{libero} suites. We find two patterns (Fig.~\ref{fig:horizon_analysis}). First, relevance patterns are highly similar for nearby steps but become less similar as the step gap grows: at Layer 14, the average cosine similarity falls from 0.982 for adjacent steps to 0.707 for the most distant ones. Second, the global Top-$k$ tokens, ranked by mean relevance over all steps, only partly cover each step's own Top-$k$: the mean overlap is 72.2\%, while the average overlap for the least-covered step in each inference is only 52.1\%. Together, these findings indicate that a global ranking captures shared relevance across steps but leaves some step-specific high-relevance tokens uncovered. This motivates a shared token set that combines a globally important core with step-wise coverage compensation under a fixed budget (Fig.~\ref{fig:motivation}(c)).

Future-step coverage poses two practical challenges. First, staged pruning may discard visual tokens before their step-wise relevance can be assessed at deeper layers~\cite{fastv,specprune,feather}. Tokens needed by particular future steps may thus be discarded prematurely, while retaining all candidates until these layers would reduce computational savings. Second, visual evidence often persists across consecutive observations~\cite{safepruner,vlacache,ttfvla,framefusion,avavla} and could help retain such tokens at low cost, but directly reusing historical selections is unreliable when the scene or the action requirement changes.

Motivated by these observations, we propose \textbf{HorizonPrune}, a training-free framework for horizon-resolved visual token pruning in action-chunk VLAs. Its core component, \textbf{Future-Action Coverage Selection (FAC)}, retains a globally important token core and greedily selects complementary tokens to reduce step-wise coverage deficits under a fixed budget. To keep FAC's candidates from being lost too early, \textbf{Risk-Guided Candidate Refresh (RGCR)} estimates the visual relevance that would be lost under early pruning and falls back to dense propagation only when this risk is high, allowing earlier pruning during stable periods. To reuse historical evidence safely, \textbf{Cross-Frame Evidence Revalidation (CFER)} matches past compensation tokens to current-frame tokens, protects reliable matches temporarily, and lets FAC re-evaluate them at their source diagnostic layers.

We evaluate HorizonPrune on LIBERO~\cite{libero} and SimplerEnv~\cite{simplerenv}. On LIBERO, HorizonPrune achieves a \textbf{97.5\%} average success rate with a $\bm{1.47\times}$ inference speedup, outperforming SpecPrune-VLA~\cite{specprune} and unpruned OpenVLA-OFT~\cite{openvlaoft} by 1.4 and 0.9 percentage points, respectively. On SimplerEnv, it achieves a \textbf{72.9\%} average success rate with a $\bm{1.45\times}$ speedup, outperforming DB-OFT~\cite{dexbotic} and SpecPrune-VLA~\cite{specprune} by 2.5 and 2.8 percentage points, respectively. On both benchmarks, Transformer-backbone FLOPs drop to \textbf{30\%} of the unpruned models. Real-world experiments on three manipulation tasks demonstrate a $\bm{1.62\times}$ policy inference speedup with comparable task success.

\noindent Our contributions are as follows:
\begin{itemize}
	\item We reveal that action-to-visual attention in action-chunk VLAs is shared yet horizon-dependent, so global token rankings may overlook step-specific visual evidence.
	
	\item We propose HorizonPrune, a training-free pruning framework. Its core module, Future-Action Coverage Selection (FAC), combines global token importance with greedy step-wise coverage compensation under a fixed budget.
	
	\item We design Risk-Guided Candidate Refresh (RGCR) to mitigate premature candidate loss and Cross-Frame Evidence Revalidation (CFER) to revalidate historical compensation evidence across frames, supporting reliable future-step coverage selection.
	
	\item Extensive experiments on LIBERO, SimplerEnv, and real-world tasks show improved success rates and consistent inference speedups.
\end{itemize}

\section{Related Work}

\noindent\textbf{Visual Token Pruning for Vision-Language Models.}
Visual token pruning reduces the inference cost of vision-language models (VLMs) by retaining a compact set of visual tokens. Existing methods estimate token importance using early-layer attention~\cite{fastv}, visual-encoder saliency~\cite{visionzip,llavaprumerge}, language-guided relevance~\cite{sparsevlm,hawk,ifprune,crisprune,quietprune,hap}, or representation transitions~\cite{transprune}. However, importance-based ranking alone may retain redundant features while missing complementary visual evidence. To mitigate these limitations, other methods promote feature diversity~\cite{divprune,vispruner,darttokens,cdpruner,agilepruner} or spatially aware selection~\cite{topv,vlmpruner,evtpivs,geo3dpruner}. FEATHER~\cite{feather} broadens spatial coverage, while PosPrune~\cite{posprune} corrects positional bias. Beyond token selection, ATP-LLaVA~\cite{atpllava} and FitPrune~\cite{fitprune} adapt retention across layers or under compute budgets, while VFlowOpt~\cite{vflowopt} and Hi-Lo Prune~\cite{hilo_prune} preserve information that pruning would otherwise discard. More directly, coverage-oriented methods select representative subsets by balancing importance, diversity, and visual coverage~\cite{coverpruner,coin,scorepruner,splitvlm,prune2drive,omnisieve}. These objectives primarily emphasize spatial or feature-level coverage rather than the relevance requirements of individual future action steps. In action-chunk VLAs, however, all future steps share a single retained token set, motivating explicit step-wise coverage modeling under a shared budget.

\noindent\textbf{Efficient Vision-Language-Action Inference.}
In VLA inference, visual token selection further benefits from task and action cues. EfficientVLA~\cite{efficientvla} balances task relevance and informational coverage, while VLA-Pruner~\cite{vlapruner} combines semantic relevance with temporally smoothed action attention. VLA-ADP~\cite{vlaadp} regulates pruning using end-effector motion, ActPrune~\cite{actprune} exploits action-derived geometric priors, and DTP~\cite{dtp} suppresses distracting visual tokens. SpecPrune-VLA~\cite{specprune} integrates historical global importance, current local attention, and an action-aware controller for layer-wise pruning. A complementary direction learns token selectors while keeping the VLA backbone frozen: VLA-ACL~\cite{vlaacl} employs action-consistency supervision, while APS-VLA~\cite{apsvla} additionally uses action-conditioned future-observation feature prediction to supervise token selection. Beyond deciding which tokens to retain, reliable acceleration also depends on when to prune and how to exploit evidence across observations. 
SAPrune~\cite{saprune} combines calibrated pruning-layer selection with attention-core retention and query-conditioned functional-diversity selection, while SAFE-Pruner~\cite{safepruner} forecasts deep-layer saliency from historical references and refreshes them when attention patterns shift. VLA-Cache~\cite{vlacache} reuses the KV states of stable tokens, and TTF-VLA~\cite{ttfvla} fuses historical and current visual representations. While these methods improve complementary evidence retention and pruning reliability, HorizonPrune addresses a distinct selection objective: explicitly balancing visual relevance coverage across individual future action steps under a shared token budget. RGCR and CFER further support this objective through prospective pruning-risk assessment and temporary protection and revalidation of historical compensation evidence.


\section{Method}
\label{sec:method}

\subsection{Framework Overview}
\label{sec:framework_overview}

\begin{figure*}[t]
	\centering
	\IfFileExists{figures/fig2_framework.pdf}{%
		\includegraphics[width=\textwidth]{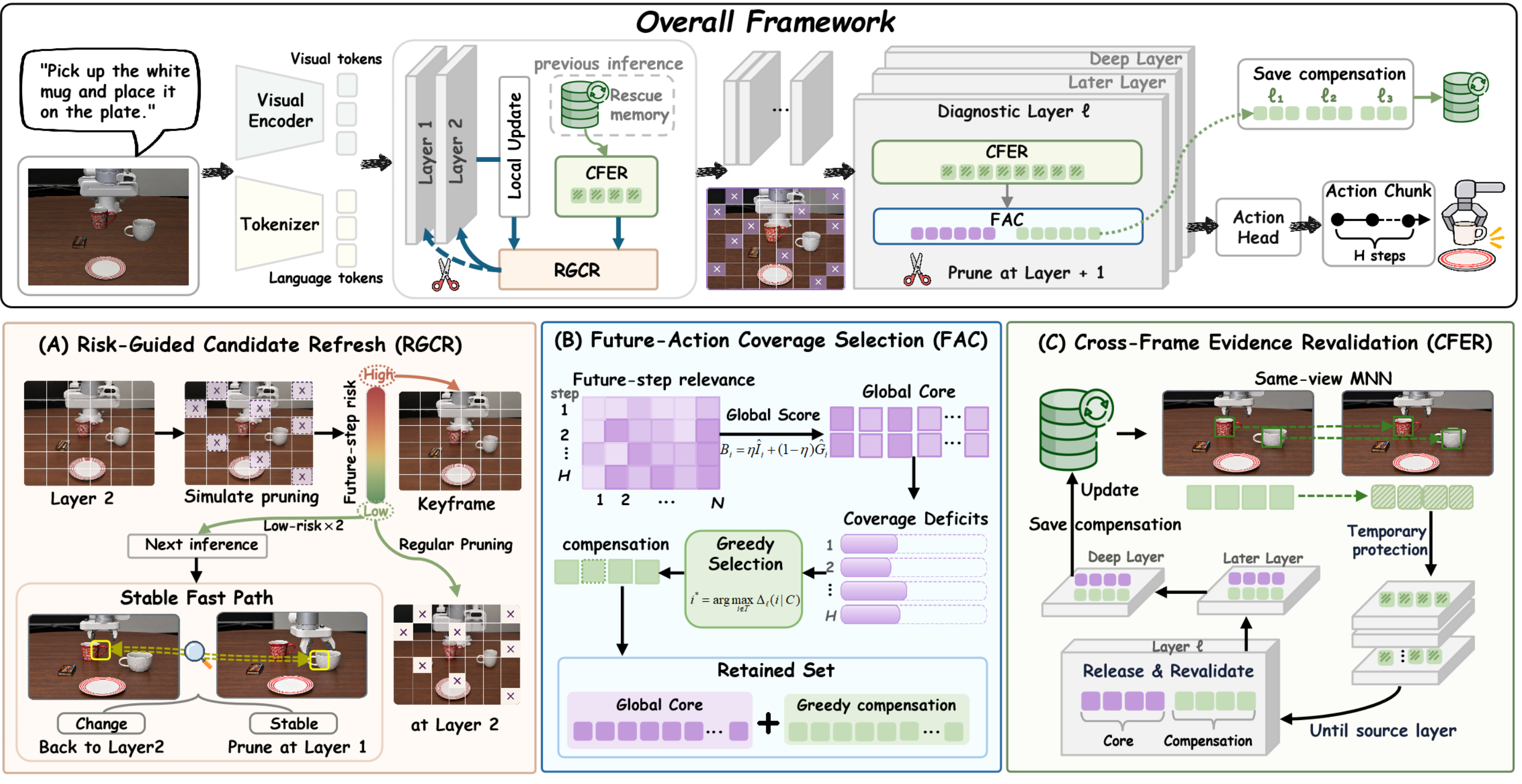}%
	}{%
		\fbox{\parbox[c][9.5cm][c]{0.96\textwidth}{
				\centering
				Figure 2 placeholder\\[0.5em]
				Place the final figure at
				\texttt{figures/fig2\_framework.png}.
		}}%
	}
	
\caption{Overview of HorizonPrune.
    (A) RGCR (\S\ref{sec:rgcr}) selects dense keyframe
    propagation or the Stable Fast Path based on
    shallow-layer risk.
    (B) FAC (\S\ref{sec:fac}) combines a global core
    with greedy future-step coverage compensation.
    (C) CFER (\S\ref{sec:cfer}) matches historical
    compensation evidence to current-frame tokens
    and protects reliable matches until FAC revalidation.}
\label{fig:framework}
\vspace{-10pt}
\end{figure*}

We propose \textbf{HorizonPrune}, a training-free visual token pruning framework for action-chunk vision-language-action (VLA) models, balancing global token importance with future-step coverage under fixed layer-wise retention budgets. Building on the staged pruning pipeline of SpecPrune-VLA~\cite{specprune}, it comprises three complementary modules (Fig.~\ref{fig:framework}): Future-Action Coverage Selection (FAC), Risk-Guided Candidate Refresh (RGCR), and Cross-Frame Evidence Revalidation (CFER). FAC estimates step-wise relevance at selected \emph{diagnostic layers} to determine token retention at subsequent pruning stages. The stage-wise budget $K_\ell$ follows the underlying pruning schedule, with $M_\ell$ slots allocated to coverage compensation.

At inference step $t$, CFER first matches historical compensation evidence to current-frame tokens for temporary protection. RGCR then selects dense propagation, regular pruning, or the Stable Fast Path based on shallow-layer risk, recent inference history, and visual similarity. During sparse inference, FAC combines a global token core with step-wise coverage compensation and re-evaluates tokens whose protection expires. On dense keyframes, visual tokens propagate without pruning. Virtual FAC performs selection only to update compensation evidence.


\subsection{Future-Action Coverage Selection}
\label{sec:fac}

Because action-chunk VLAs predict multiple
future actions from a shared visual token set,
selection based solely on aggregate importance
may overlook step-specific evidence. FAC
therefore retains a global token core and
compensates step-wise coverage deficits.

\noindent\textbf{Future-Step Visual Relevance.}
At inference step $t$, let $H$ be the action-chunk
length, $\mathcal V_t^{(\ell)}$ the visual candidates
at layer $\ell$, and $\mathcal Q_{t,h}$
the $d_{\mathrm a}$ consecutive action-query positions
for future step $h$ ($h\in\{1,\ldots,H\}$), where $d_{\mathrm a}$ is the action
dimensionality. In OpenVLA-OFT, the hidden states at these positions are passed to the continuous action head. In DB-OFT, the positions correspond to noisy-action embeddings, excluding the diffusion-timestep embedding. We estimate step-wise visual relevance by averaging attention from these queries to visual tokens across heads:
\vspace{-5pt}
\begin{equation}
	R_{t,h,i}^{(\ell)}
	\!\mathrel{=}\!\frac{1}{N_{\mathrm{head}}|\mathcal Q_{t,h}|}
	\sum_{r=1}^{N_{\mathrm{head}}}
	\sum_{q\in\mathcal Q_{t,h}}
	\bm{A}_{t,r}^{(\ell)}[q,i],
	\label{eq:fac_relevance}
\end{equation}
where $\bm{A}_{t,r}^{(\ell)}[q,i]$ is the attention weight from action query $q$ to visual token $i$ in head $r$. The matrix $\bm{R}_t^{(\ell)}\in\mathbb R_{\geq0}^{H\times|\mathcal V_t^{(\ell)}|}$ serves as a proxy for step-specific visual relevance.

\noindent\textbf{Global Core Selection.}
FAC combines mean future-step relevance with accumulated token importance from SpecPrune-VLA~\cite{specprune}:
\vspace{-2pt}
\begin{equation}
	G_{t,i}^{(\ell)}\!=\!\frac{1}{H}
	\sum\nolimits_{h=1}^{H}R_{t,h,i}^{(\ell)},\;
	B_{t,i}^{(\ell)}\!=\!
	\eta\widehat I_{t,i}^{(\ell-1)}
	+(1-\eta)\widehat G_{t,i}^{(\ell)},
	\label{eq:fac_global}
\end{equation}
where $I_{t,i}^{(\ell-1)}$ denotes the accumulated importance score from the preceding layer, $\widehat{\cdot}$ denotes min--max normalization over visual candidates, and $\eta\in[0,1]$ controls their balance.

Given a retention budget $K_\ell$ with $M_\ell$
slots reserved for compensation, let
$\mathcal P_t^{(\ell)}$ denote tokens whose CFER
protection remains active beyond diagnostic
layer $\ell$. Tokens whose protection expires
at layer $\ell$ are released before FAC selection. With
$k_\ell=K_\ell-M_\ell-|\mathcal P_t^{(\ell)}|$,
FAC selects the highest-scoring unprotected
tokens as the global core:
\vspace{-3pt}
\begin{equation}
	\mathcal A_t^{(\ell)}
	\!\mathrel{=}\!\operatorname{TopK}_{k_\ell}
	\Bigl(\{B_{t,i}^{(\ell)}\}_{i\in
		\mathcal V_t^{(\ell)}\setminus
		\mathcal P_t^{(\ell)}}\Bigr).
	\label{eq:fac_core}
\end{equation}
Here, $\operatorname{TopK}_k$ returns the indices of the $k$ largest input scores. CFER enforces $|\mathcal P_t^{(\ell)}|
\leq K_\ell-M_\ell$, so protected tokens
occupy slots within the same retention budget.

\noindent\textbf{Future-Step Coverage Deficit.}
We define the reference coverage for step $h$
as the maximum relevance attainable by selecting
$K_\ell$ tokens from the current candidate set:
\begin{equation}
	C_{t,h}^{\star(\ell)}\!=\!
	\sum\nolimits_{i\in\operatorname{TopK}_{K_\ell}(\bm R_{t,h,:}^{(\ell)})}
	R_{t,h,i}^{(\ell)}.
	\label{eq:fac_reference}
\end{equation}
Here, $\bm R_{t,h,:}^{(\ell)}$ denotes the vector of relevance scores for future step $h$.
For a retained set $\mathcal T$, the step-wise coverage deficit is
\begin{equation}
	u_{t,h}^{(\ell)}(\mathcal T)
	\!\mathrel{=}\!\Bigl[\tau_{\mathrm C} C_{t,h}^{\star(\ell)}
	-\sum_{i\in\mathcal T}R_{t,h,i}^{(\ell)}\Bigr]_+,
	\label{eq:fac_deficit}
\end{equation}
where $\tau_{\mathrm C}\in[0,1]$ is the target coverage
ratio and $[x]_+=\max(x,0)$.

\noindent\textbf{Greedy Coverage Compensation.}
After fixing the protected set and global core,
FAC allocates the remaining $M_\ell$ slots to
compensation. Let
$Z_t^{(\ell)}=\sum_{h=1}^{H}C_{t,h}^{\star(\ell)}+\epsilon$
and $\mathcal T_0=\mathcal P_t^{(\ell)}\cup\mathcal A_t^{(\ell)}$.
We formulate the budget-constrained objective as
\vspace{-10pt}
\begin{equation}
    \begin{aligned}
        \max_{\mathcal T}\quad&
        \frac{1}{K_\ell}
        \sum_{i\in\mathcal T}B_{t,i}^{(\ell)}
        -\frac{\alpha}{Z_t^{(\ell)}}
        \sum_{h=1}^{H}u_{t,h}^{(\ell)}(\mathcal T)\\
        \mathrm{s.t.}\quad&
        \mathcal T_0\subseteq\mathcal T\subseteq\mathcal V_t^{(\ell)},
        \quad |\mathcal T|=K_\ell,
    \end{aligned}
    \label{eq:fac_objective}
\end{equation}
where $\alpha\geq0$ balances global importance
and future-step coverage, and $\epsilon>0$
prevents division by zero.

Starting with $\mathcal C=\varnothing$ and
$\mathcal T=\mathcal T_0\cup\mathcal C$, the marginal gain
of adding an unselected token $i$ is
\begin{equation}
	\Delta_\ell(i\mid\mathcal C)
	\!\mathrel{=}\!\frac{B_{t,i}^{(\ell)}}{K_\ell}
	+\frac{\alpha}{Z_t^{(\ell)}}
	\sum_{h=1}^{H}
	\min\!\bigl\{
	R_{t,h,i}^{(\ell)},
	u_{t,h}^{(\ell)}(\mathcal T)
	\bigr\}.
	\label{eq:fac_gain}
\end{equation}
At each iteration, FAC selects the candidate
with the largest marginal gain and updates
the coverage deficits. Diminishing coverage
gains favor tokens relevant to undercovered
steps. After $M_\ell$ iterations,
$\mathcal T_{\mathrm{retain},t}^{(\ell)}=\mathcal T_0\cup\mathcal C$
contains exactly $K_\ell$ tokens for the
subsequent pruning stage.


\subsection{Risk-Guided Candidate Refresh}
\label{sec:rgcr}

FAC can assess only tokens that reach its diagnostic layers. Earlier pruning may discard evidence important to individual future steps. RGCR uses shallow-layer risk to trigger dense propagation when needed, while allowing earlier pruning after sustained low-risk assessments.

\noindent\textbf{Future-Step Risk Assessment.}
During regular risk assessment, all visual tokens
reach a shallow layer $g$ before pruning.
RGCR simulates the early-pruning
rule~\cite{specprune} without removing tokens, yielding a
prospective retained set $\widetilde{\mathcal U}_t$
that satisfies the early retention budget
while keeping all protected tokens.
The prospective discarded attention mass is
\begin{equation}
	\delta_{t,h}^{(g)}\!=\!
	\sum\nolimits_{i\in\mathcal V_t^{(g)}
		\setminus\widetilde{\mathcal U}_t}
	R_{t,h,i}^{(g)},\;
	\rho_t\!=\!
	\max\nolimits_{1\leq h\leq H}\delta_{t,h}^{(g)}.
	\label{eq:rgcr_risk}
\end{equation}

Taking the maximum prevents losses concentrated in a single future step from being obscured by averaging. If $\rho_t>\tau_{\mathrm{KF}}$, RGCR triggers
a dense keyframe: all visual tokens propagate
without pruning, while virtual FAC updates
compensation evidence at the diagnostic layers
without historical protection. Otherwise, early pruning proceeds using the prospective retained set
$\widetilde{\mathcal U}_t$. A consecutive low-risk counter increments
when $\rho_t<\tau_{\mathrm{off}}$ and resets
otherwise, where
$\tau_{\mathrm{off}}<\tau_{\mathrm{KF}}$.

\noindent\textbf{Stable Fast Path.}
After consecutive low-risk assessments, RGCR
permits pruning before layer $g$ when projected
visual features of consecutive observations are
sufficiently similar. Otherwise, all visual
candidates reach layer $g$ for renewed risk
assessment. Regular assessment also resumes after a bounded number of fast-path inferences. Visual change alone does not trigger a dense keyframe.


\subsection{Cross-Frame Evidence Revalidation}
\label{sec:cfer}

Visual evidence may persist across consecutive
observations~\cite{safepruner,vlacache}, but directly reusing historical
selections can overlook changes in the scene
or action requirements. Early pruning may also
discard the corresponding tokens before they
reach FAC. CFER therefore matches historical
compensation evidence to current-frame tokens
and protects reliable matches for FAC revalidation.

\noindent\textbf{Cross-Frame Evidence Matching.}
CFER records compensation tokens that reduce at least one future-step coverage deficit during FAC selection, including virtual FAC on dense keyframes. Each event $e=(v_e,\bm p_e,\bm\phi_e,\ell_e)$ stores
its camera view, spatial position, pre-pruning
matching feature, and source diagnostic layer.
Events from the same visual patch across
diagnostic layers are merged, retaining the
deepest source layer. The resulting events
form the memory $\mathcal E_t$ for the next
inference step.

Before pruning at inference step $t$, CFER scores each event $e\in\mathcal E_{t-1}$ against each current-frame token $j$ from the same camera view:
\begin{equation}
	m_{e,j}^{(t)}
	\!\mathrel{=}\!\cos(\bm\phi_e,\bm\phi_{t,j})
	-\lambda_{\mathrm{pos}}
	d_{\mathrm{spatial}}(\bm p_e,\bm p_{t,j}),
	\label{eq:cfer_matching}
\end{equation}
where $d_{\mathrm{spatial}}$ measures the distance between normalized spatial coordinates, and $\lambda_{\mathrm{pos}}$ controls the spatial penalty. Historical and current matching features are extracted from the same pre-pruning representation stage. Mutual nearest-neighbor (MNN) matching
based on $m_{e,j}^{(t)}$, followed by score
thresholding, identifies reliable correspondences.

\noindent\textbf{Temporary Protection and Revalidation.}
CFER prioritizes reliable matches by their
matching scores, subject to the retention
budgets of all intervening pruning stages.
Protection extends to the deepest source
diagnostic layer, where it expires before
FAC selection. Matched tokens are thus
re-evaluated under current-frame relevance
rather than retained solely because of their
historical selection.
\section{Experiments}
\subsection{Experimental Settings}
\label{sec:experimental_settings}

\begin{table*}[t]
    \centering
    \caption{\textbf{Comparison with state-of-the-art methods on
    LIBERO~\cite{libero} using OpenVLA-OFT~\cite{openvlaoft}.}
    Best results in each column are in \textbf{bold}, and the
    second-best results are \underline{underlined}.}
    \label{tab:libero_comparison}
    \vspace{-4pt}

    \begingroup
    \fontsize{7.3}{9.2}\selectfont
    \setlength{\tabcolsep}{2pt}
    \renewcommand{\arraystretch}{1.02}
    \setlength{\aboverulesep}{0.25ex}
    \setlength{\belowrulesep}{0.25ex}

    \begin{tabularx}{\textwidth}{
            @{}l
            *{4}{>{\centering\arraybackslash}X}
            >{\centering\arraybackslash}p{2.0cm}
            *{2}{>{\centering\arraybackslash}X}@{}
        }
        \toprule

        \multirow{2}{*}[-0.7pt]{\textbf{Method}}
        & \multicolumn{4}{c}{\textbf{Success Rate}}
        & \multirow{2}{*}[-0.7pt]{\textbf{Avg. Speedup}}
        & \multirow{2}{*}[-0.7pt]{\textbf{Avg. SR}}
        & \multirow{2}{*}[-0.7pt]{\textbf{FLOPs}}
        \\[-1.5pt]

        \cmidrule(lr){2-5}

        & \textbf{Spatial}
        & \textbf{Object}
        & \textbf{Goal}
        & \textbf{Long}
        & & &
        \\[-1.0pt]

        \midrule

        OpenVLA-OFT~\cite{openvlaoft}
        & 97.6\% & 96.5\% & \textbf{97.9\%} & \textbf{94.5\%}
        & 1.00$\times$ & 96.6\% & 100\% \\

        + FastV~\cite{fastv} [ECCV'24]
        & 94.6\% & 95.8\% & 94.0\% & 88.8\%
        & 1.44$\times$ & 93.3\% & 57\% \\

        + DivPrune~\cite{divprune} [CVPR'25]
        & 92.4\% & 91.2\% & 89.0\% & 84.8\%
        & 1.46$\times$ & 89.4\% & 54\% \\

        + SparseVLM~\cite{sparsevlm} [ICML'25]
        & 96.8\% & 94.2\% & 97.6\% & \underline{93.6\%}
        & 1.28$\times$ & 95.6\% & 77\% \\

        + VLA-Cache~\cite{vlacache} [NeurIPS'25]
        & \underline{99.0\%} & \underline{97.7\%}
        & 97.4\% & \underline{93.6\%}
        & 1.07$\times$ & \underline{96.9\%} & 83\% \\

        + EfficientVLA~\cite{efficientvla} [NeurIPS'25]
        & 96.5\% & 91.1\% & 96.0\% & 72.1\%
        & $\bm{1.52\times}$ & 88.9\% & \underline{35\%} \\

        + SpecPrune-VLA~\cite{specprune} [ICML'26]
        & 97.4\% & 95.8\% & 97.7\% & 93.4\%
        & 1.46$\times$ & 96.1\% & 43\% \\

        \rowcolor{blue!7}
        \textbf{+ HorizonPrune (Ours)}
        & \textbf{99.2\%} & \textbf{99.2\%}
        & \underline{97.8\%} & \underline{93.6\%}
        & \underline{$1.47\times$}
        & \textbf{97.5\%} & \textbf{30\%} \\

        \bottomrule
    \end{tabularx}
    \endgroup
\end{table*}

\begin{table*}[t]
    \centering
    \caption{\textbf{Comparison with state-of-the-art methods on
    SimplerEnv~\cite{simplerenv} using DB-OFT~\cite{dexbotic}.}
    Best results in each column are in \textbf{bold}, and the
    second-best results are \underline{underlined}.}
    \label{tab:simplerenv_comparison}
    \vspace{-4pt}

    \begingroup
    \fontsize{7.3}{9.2}\selectfont
    \setlength{\tabcolsep}{2pt}
    \renewcommand{\arraystretch}{1.02}
    \setlength{\aboverulesep}{0.25ex}
    \setlength{\belowrulesep}{0.25ex}

    \begin{tabularx}{\textwidth}{
            @{}l
            *{4}{>{\centering\arraybackslash}X}
            >{\centering\arraybackslash}p{2.1cm}
            >{\centering\arraybackslash}p{1.85cm}
            >{\centering\arraybackslash}p{1.15cm}@{}
        }
        \toprule

        \multirow{2}{*}[-0.7pt]{\textbf{Method}}
        & \multicolumn{4}{c}{\textbf{Success Rate}}
        & \multirow{2}{*}[-0.7pt]{\textbf{Avg. Speedup}}
        & \multirow{2}{*}[-0.7pt]{\textbf{Avg. SR}}
        & \multirow{2}{*}[-0.7pt]{\textbf{FLOPs}}
        \\[-1.5pt]

        \cmidrule(lr){2-5}

        & \textbf{Put Carrot}
        & \textbf{Put Spoon}
        & \textbf{Stack Cube}
        & \textbf{Put Eggplant}
        & & &
        \\[-1.0pt]

        \midrule

        DB-OFT~\cite{dexbotic}
        & \underline{64.1\%} & \textbf{89.2\%}
        & \underline{30.8\%} & 97.5\%
        & 1.00$\times$ & \underline{70.4\%} & 100\% \\

        + FastV~\cite{fastv} [ECCV'24]
        & 59.8\% & 83.5\% & 24.0\% & 94.0\%
        & 1.40$\times$ & 65.3\% & 56\% \\

        + DivPrune~\cite{divprune} [CVPR'25]
        & 60.7\% & 85.0\% & 24.8\% & 96.3\%
        & 1.43$\times$ & 66.7\% & 54\% \\

        + SparseVLM~\cite{sparsevlm} [ICML'25]
        & 62.2\% & 86.4\% & 26.8\% & 96.3\%
        & 1.28$\times$ & 67.9\% & 75\% \\

        + SpecPrune-VLA~\cite{specprune} [ICML'26]
        & 63.8\% & \underline{88.7\%}
        & 30.0\% & \underline{98.0\%}
        & \underline{$1.44\times$}
        & 70.1\% & \underline{42\%} \\

        \rowcolor{blue!7}
        \textbf{+ HorizonPrune (Ours)}
        & \textbf{66.7\%} & \textbf{89.2\%}
        & \textbf{37.5\%} & \textbf{98.3\%}
        & $\bm{1.45\times}$
        & \textbf{72.9\%} & \textbf{30\%} \\

        \bottomrule
    \end{tabularx}
    \endgroup
    \vspace{-5pt}
\end{table*}

\noindent\textbf{Benchmarks and Evaluation.}
We evaluate HorizonPrune on two robotic manipulation benchmarks, LIBERO~\cite{libero} and SimplerEnv~\cite{simplerenv}, covering diverse tasks and VLA architectures. LIBERO comprises four task suites: Spatial, Object, Goal, and \NewRevision{Long (LIBERO-10)}, each containing 10 tasks evaluated over
50 rollouts, totaling 2,000 evaluation
episodes. For SimplerEnv, we adopt the WidowX Visual Matching setting with four tasks: Put Carrot on Plate, Put Spoon on Towel, Stack Cube, and Put Eggplant in Yellow Basket. We report task success rate (SR), end-to-end inference speedup, and Transformer-backbone FLOPs relative to the corresponding unpruned model.

\noindent\textbf{Baselines.}
We adopt OpenVLA-OFT~\cite{openvlaoft} and DB-OFT~\cite{dexbotic} as the underlying VLA models for LIBERO and SimplerEnv, respectively. OpenVLA-OFT uses dual-view observations with a multilayer perceptron (MLP) action head, whereas DB-OFT employs a diffusion-based action expert with a single camera view. We compare HorizonPrune with six methods: FastV~\cite{fastv}, DivPrune~\cite{divprune}, SparseVLM~\cite{sparsevlm}, VLA-Cache~\cite{vlacache}, EfficientVLA~\cite{efficientvla}, and SpecPrune-VLA~\cite{specprune}. 

\noindent\textbf{Implementation Details.}
HorizonPrune requires no additional training or parameter updates. For OpenVLA-OFT, the action chunk length is $H=8$. FAC computes step-wise visual relevance at Layers 14, 19, and 24, followed by pruning at Layers 15, 20, and 25, with $\NewRevision{M_\ell=M=8}$ compensation slots per layer. For DB-OFT, future-step queries correspond to the positions of noisy-action embeddings, excluding the diffusion-timestep embedding. The static and dynamic retention ratios are $S=0.80$ and $D=0.95$, respectively. RGCR assesses pruning risk at Layer 2 and activates the Stable Fast Path after two consecutive low-risk assessments, allowing up to eight consecutive fast-path inferences. Simulation inference is performed on a single NVIDIA A800 GPU.

\subsection{Comparison with State-of-the-Art Methods}
\label{sec:sota_comparison}

\noindent\textbf{Results on LIBERO.}
As shown in Table~\ref{tab:libero_comparison}, HorizonPrune achieves the highest average success rate of 97.5\%, outperforming OpenVLA-OFT and SpecPrune-VLA by 0.9 and 1.4 percentage points, respectively. It delivers a $1.47\times$ inference speedup with 30\% of the unpruned Transformer-backbone FLOPs, compared with a $1.46\times$ speedup and 43\% FLOPs for SpecPrune-VLA. On LIBERO-Object, HorizonPrune achieves 99.2\% success, compared with 95.8\% for SpecPrune-VLA. VLA-Cache achieves 96.9\% average success with a $1.07\times$ speedup, whereas EfficientVLA reaches a $1.52\times$ speedup at a lower average success rate of 88.9\%.

\noindent\textbf{Results on SimplerEnv.}
As shown in Table~\ref{tab:simplerenv_comparison}, HorizonPrune achieves the highest average success rate of 72.9\% using diffusion-based DB-OFT, outperforming the unpruned model and SpecPrune-VLA by 2.5 and 2.8 percentage points, respectively. It delivers a $1.45\times$ inference speedup with 30\% of the unpruned Transformer-backbone FLOPs, compared with a $1.44\times$ speedup and 42\% FLOPs for SpecPrune-VLA. Notably, HorizonPrune improves Stack Cube success
from 30.0\% to 37.5\% over SpecPrune-VLA,
with the largest gain occurring on the most
challenging task for DB-OFT.

\subsection{Ablation Studies}
\noindent\textbf{Component Ablation.}
Table~\ref{tab:component_ablation} evaluates FAC, RGCR, and CFER on LIBERO. FAC alone achieves 96.50\% average success with a $1.51\times$ speedup, closely matching unpruned OpenVLA-OFT (96.6\%), whereas RGCR alone achieves 95.90\% success. Adding RGCR or CFER to FAC increases average success to 96.85\% and 97.05\%, respectively. The full model achieves 97.45\% average success with a $1.47\times$ speedup, improving LIBERO-10 success from 91.8\% (FAC alone) to 93.6\%. These gains are consistent with the complementary roles of RGCR and CFER in mitigating premature candidate loss and revalidating cross-frame evidence.

\begin{table}[t]
	\centering	
	\caption{Component ablation on LIBERO~\cite{libero}. Baseline: unpruned OpenVLA-OFT~\cite{openvlaoft}. Full combines FAC, RGCR, and CFER.}	
	\label{tab:component_ablation}
	\vspace{-4pt}
	\begingroup
	\fontsize{7.3}{9.2}\selectfont
	\setlength{\tabcolsep}{1pt}
	\renewcommand{\arraystretch}{1.02}
	\setlength{\aboverulesep}{0.25ex}
	\setlength{\belowrulesep}{0.25ex}
	
	\begin{tabularx}{\columnwidth}{
			@{}l
			*{4}{>{\centering\arraybackslash}X}
			>{\centering\arraybackslash}p{1.10cm}
			>{\centering\arraybackslash}p{1.25cm}@{}
		}
		\toprule
		
		\multirow{2}{*}[-0.7pt]{\textbf{Variant}}
		& \multicolumn{4}{c}{\textbf{Success Rate (\%)}}
		& \multicolumn{2}{c}{\textbf{Average}}
		\\[-1.5pt]
		
		\cmidrule(lr){2-5}
		\cmidrule(l){6-7}
		
		& \textbf{Spatial}
		& \textbf{Object}
		& \textbf{Goal}
		& \textbf{Long}
		& \textbf{SR (\%)}
		& \textbf{Speedup}
		\\[-1.0pt]
		
		\midrule
		
		Baseline
		& 97.6 & 96.5 & 97.9 & 94.5
		& 96.63 & 1.00$\times$ \\
		
		FAC
		& 98.8 & 98.0 & 97.4 & 91.8
		& 96.50 & 1.51$\times$ \\
		
		RGCR
		& 98.2 & 97.2 & 97.2 & 91.0
		& 95.90 & 1.51$\times$ \\
		
		FAC + RGCR
		& 99.0 & 98.4 & 97.6 & 92.4
		& 96.85 & 1.49$\times$ \\
		
		FAC + CFER
		& 99.0 & 98.8 & 97.6 & 92.8
		& 97.05 & 1.51$\times$ \\
		
		\rowcolor{blue!7}
		\textbf{Full (Ours)}
		& 99.2 & 99.2 & 97.8 & 93.6
		& 97.45 & 1.47$\times$ \\
		
		\bottomrule
	\end{tabularx}
	\endgroup
\end{table}

\noindent\textbf{Compensation Strategy Comparison.}
We compare four compensation strategies using the same global core and $M=8$ compensation slots under a fixed token budget, with RGCR and CFER disabled. Global Relevance selects tokens by global importance, Random samples non-core candidates, and Feature Diversity prioritizes diverse features, whereas FAC greedily reduces future-step coverage deficits. As shown in Table~\ref{tab:compensation_strategy}, FAC achieves the highest average success rate of 96.50\%, outperforming Global Relevance, Feature Diversity, and Random by 0.75, 0.40, and 1.15 percentage points, respectively. This suggests that future-step coverage provides
a more effective compensation criterion than
global relevance or feature diversity alone.

\begin{table}[t]
	\centering
	\caption{Comparison of compensation selection strategies
on LIBERO~\cite{libero} with $M=8$ and RGCR/CFER disabled.}
	\label{tab:compensation_strategy}
	\vspace{-4pt}
	
	\begingroup
	\fontsize{7.3}{9.2}\selectfont
	\setlength{\tabcolsep}{1.6pt}
	\renewcommand{\arraystretch}{1.02}
	\setlength{\aboverulesep}{0.25ex}
	\setlength{\belowrulesep}{0.25ex}
	
	\begin{tabularx}{\columnwidth}{
			@{}>{\raggedright\arraybackslash}p{2.15cm}
			*{4}{>{\centering\arraybackslash}X}
			>{\centering\arraybackslash}p{1.0cm}@{}
		}
		\toprule
		\multirow{2}{*}{\textbf{Strategy}}
		& \multicolumn{4}{c}{\textbf{Success Rate (\%)}} 
		& \multirow{2}{*}{\NewRevision{\shortstack{\textbf{Avg.}\\\textbf{SR (\%)}}}} \\
		\cmidrule(lr){2-5}
		& \textbf{Spatial}
		& \textbf{Object}
		& \textbf{Goal}
		& \textbf{Long}
		& \\
		\midrule
		
		Global Relevance
		& 98.0 & 97.2 & 97.0 & 90.8 & 95.75 \\
		
		Random
		& 97.6 & 96.8 & 96.6 & 90.4 & 95.35 \\
		
		Feature Diversity
		& 98.4 & 97.6 & 97.2 & 91.2 & 96.10 \\
		
		\rowcolor{blue!7}
		\textbf{FAC (Ours)}
		& 98.8
		& 98.0
		& 97.4
		& 91.8
		& 96.50 \\
		
		\bottomrule
	\end{tabularx}
	\endgroup
\end{table}

\begin{figure}[t]
	\centering
	\includegraphics[width=\columnwidth]{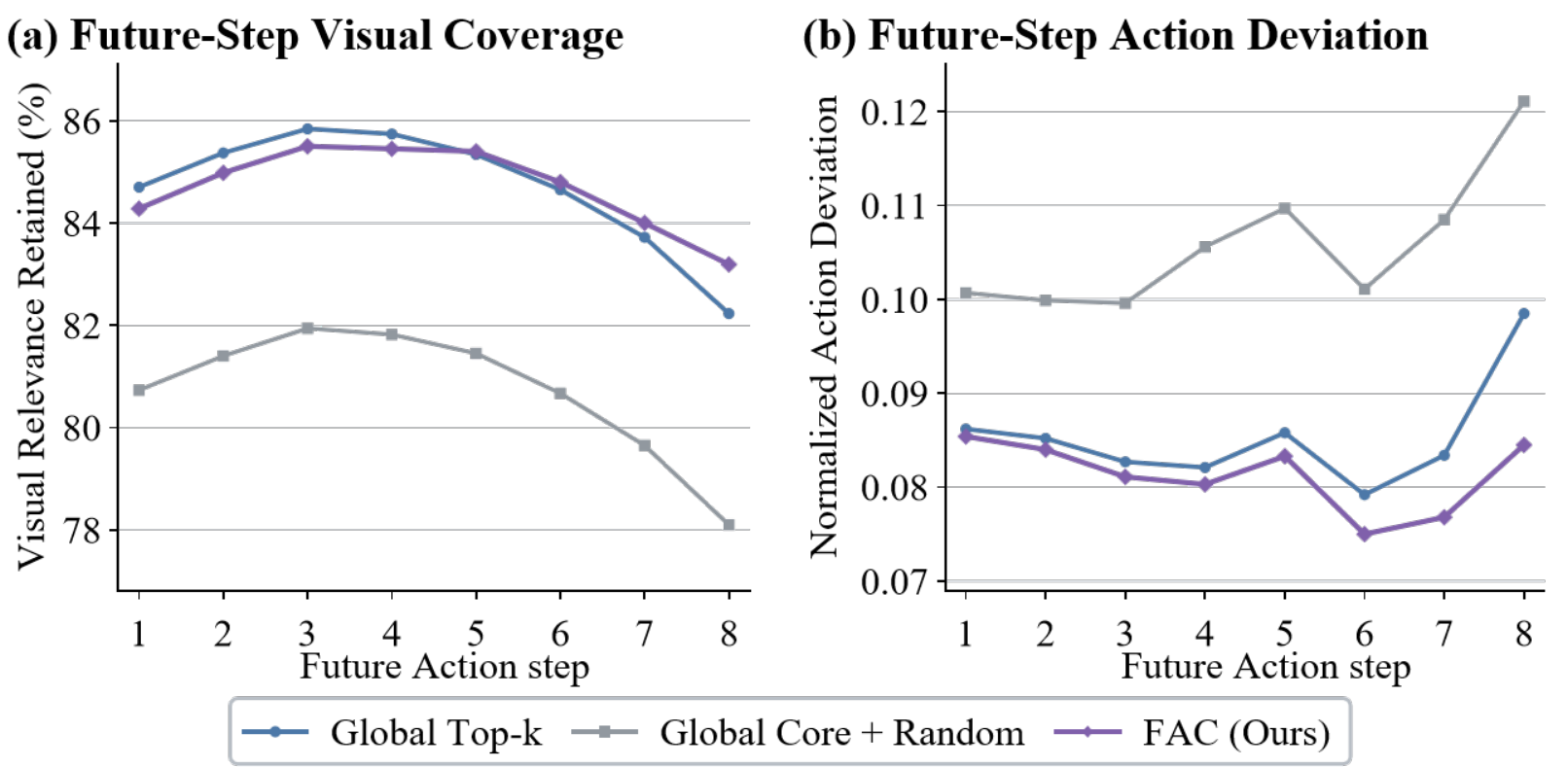}
\caption{Horizon-wise coverage and action consistency\NewRevision{\enspace under a fixed token budget ($K=80$)}, with RGCR and CFER disabled.
	(a) Step-wise fraction of the unpruned model's
	action-to-visual relevance mass retained.
	(b) Mean normalized action deviation from unpruned
	predictions. Lower is better.}
	\label{fig:horizon_validation}
\end{figure}

\noindent\textbf{Horizon-Wise Coverage and Action Consistency.}
With RGCR and CFER disabled, we compare Global Top-$k$, Global Core + Random, and FAC under the same token budget. As shown in Fig.~\ref{fig:horizon_validation}(a), Global Top-$k$ retains slightly more relevance at Steps 1--4, whereas FAC retains more at Steps 6--8, reflecting its allocation of compensation slots to undercovered future steps. Figure~\ref{fig:horizon_validation}(b) shows that FAC achieves the lowest mean normalized action deviation from unpruned OpenVLA-OFT predictions across all eight steps. These results indicate that FAC better balances visual relevance across future steps while producing action predictions closer to the unpruned model
under the same token budget.

\subsection{Sensitivity Analysis}
\label{sec:sensitivity_analysis}

\begin{figure}[t]
  \centering
  \IfFileExists{figures/fig4_retention_sensitivity.pdf}{%
      \includegraphics[width=\columnwidth]{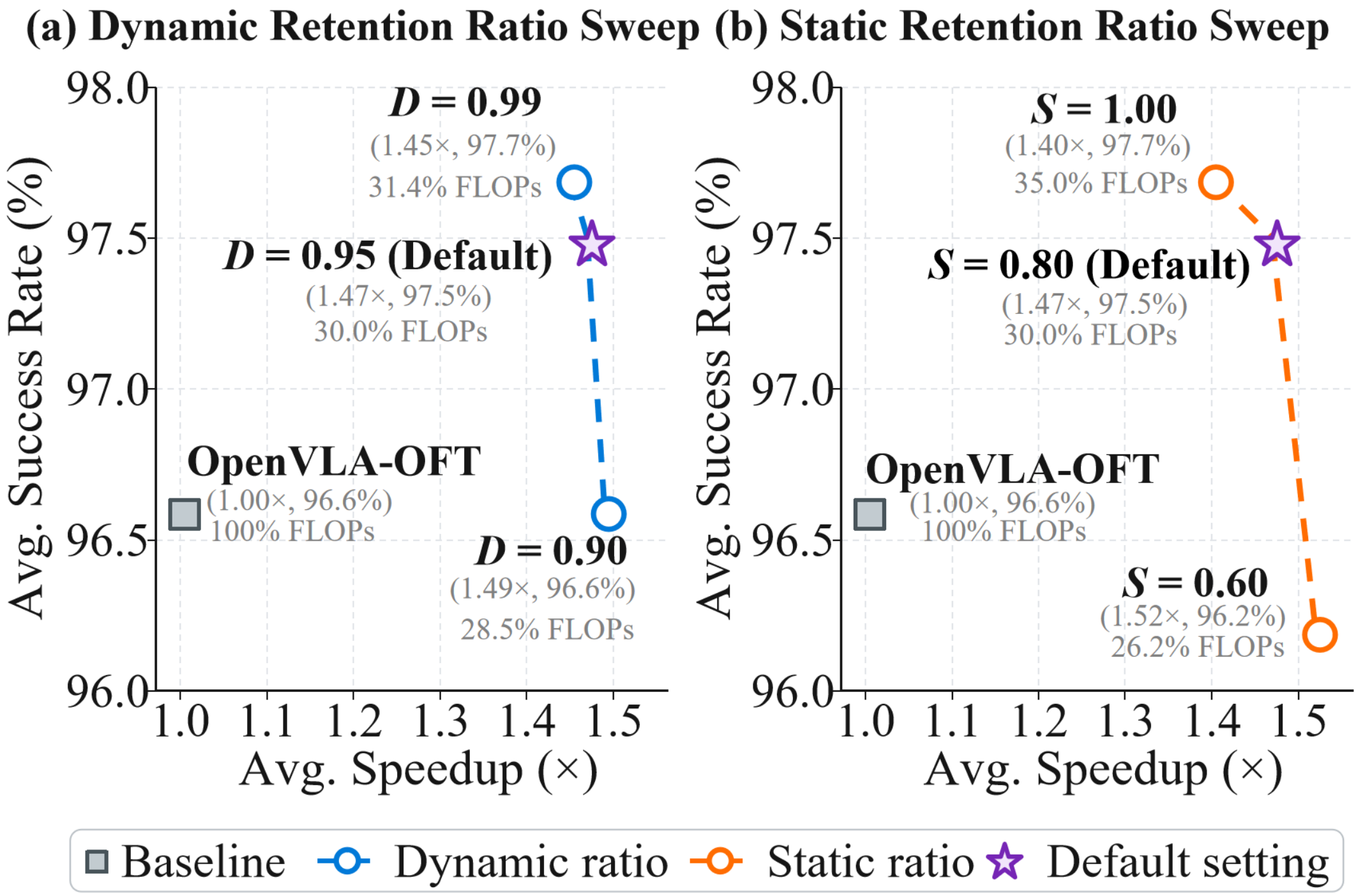}%
  }{%
      \fbox{%
          \parbox[c][4.0cm][c]{0.95\columnwidth}{%
              \centering Figure 4 placeholder \\[0.6em]
              Add \texttt{figures/fig4_retention\_sensitivity.pdf}.%
          }%
      }%
  }%
  \caption{Retention-ratio sensitivity on LIBERO.
    (a) Dynamic ratio $D$ at $S\!=\!0.80$.
    (b) Static ratio $S$ at $D\!=\!0.95$.
    Labels indicate Transformer-backbone FLOPs, with purple stars denoting the default settings.}
  \label{fig:retention_sensitivity}
\end{figure}

\noindent\textbf{Retention Ratio Sensitivity.}
Figure~\ref{fig:retention_sensitivity} examines the trade-off between task success and inference efficiency under different retention ratios. With $S=0.80$, increasing $D$ from 0.90 to 0.99 improves the average success rate from 96.6\% to 97.7\%, while reducing the speedup from $1.49\times$ to $1.45\times$. Similarly, increasing $S$ from 0.60 to 1.00 with $D=0.95$ improves the success rate from 96.2\% to 97.7\%, while reducing the speedup from $1.52\times$ to $1.40\times$. We adopt $S=0.80$ and $D=0.95$ to balance task success and inference efficiency.

\noindent\textbf{Compensation Slot Sensitivity.}
Table~\ref{tab:slot_sensitivity} examines the effect of the compensation budget $M$. Increasing $M$ from 0 to 8 improves the average success rate from 96.25\% to 97.45\%, with LIBERO-10 increasing from 90.0\% to 93.6\%. Under a fixed token budget, further increasing $M$ to 12 or 16 shifts more slots away from the global core without improving success rates, while slightly reducing inference speedup. We therefore adopt $M=8$ as the default compensation budget.
\begin{table}[t]
	\centering
	\caption{Sensitivity to FAC compensation slots $M$ on LIBERO~\cite{libero}.}
	\label{tab:slot_sensitivity}
	\vspace{-4pt}
	
	\begingroup
	\fontsize{7.3}{9.2}\selectfont
	\setlength{\tabcolsep}{1pt}
	\renewcommand{\arraystretch}{1.02}
	\setlength{\aboverulesep}{0.25ex}
	\setlength{\belowrulesep}{0.25ex}
	
	\begin{tabularx}{\columnwidth}{
			@{}>{\raggedright\arraybackslash}p{0.9cm}
			*{4}{>{\centering\arraybackslash}X}
			>{\centering\arraybackslash}p{1.10cm}
			>{\centering\arraybackslash}p{1.25cm}@{}
		}
		\toprule
		
		\multirow{2}{*}[-0.7pt]{$\Revision{\bm{M}}$}
		& \multicolumn{4}{c}{\textbf{Success Rate (\%)}}
		& \multicolumn{2}{c}{\textbf{Average}}
		\\[-1.5pt]
		
		\cmidrule(lr){2-5}
		\cmidrule(l){6-7}
		
		& \textbf{Spatial}
		& \textbf{Object}
		& \textbf{Goal}
		& \textbf{Long}
		& \textbf{SR (\%)}
		& \textbf{Speedup}
		\\[-1.0pt]
		
		\midrule
		
		0
		& 99.6 & 98.8 & 96.6 & 90.0
		& 96.25 & 1.499$\times$ \\
		
		4
		& 99.2 & 99.0 & 97.6 & 92.8
		& 97.15 & 1.479$\times$ \\
		
		\rowcolor{blue!7}
		\textbf{8}
		& 99.2 & 99.2 & 97.8 & 93.6
		& 97.45 & 1.473$\times$ \\
		
		12
		& 99.2 & 99.2 & 97.8 & 93.6
		& 97.45 & 1.471$\times$ \\
		
		16
		& 99.2 & 99.2 & 97.8 & 93.6
		& 97.45 & 1.465$\times$ \\
		
		\bottomrule
	\end{tabularx}
	\endgroup
\end{table}

\noindent\textbf{Coverage Weight Sensitivity.}
Table~\ref{tab:weight_sensitivity} examines
the effect of the coverage weight $\alpha$
in FAC. Increasing $\alpha$ from 6 to 10
improves the average success rate from
96.70\% to 97.45\%, whereas further
increasing it to 15 reduces the success
rate to 97.25\%. We therefore adopt
$\alpha=10$ as the default.
\begin{table}[t]
	\centering
	\caption{Sensitivity to the FAC coverage weight $\alpha$ on LIBERO~\cite{libero}.}
	
	\label{tab:weight_sensitivity}
	\vspace{-4pt}
	
	\begingroup
	\fontsize{7.3}{9.2}\selectfont
	\setlength{\tabcolsep}{1pt}
	\renewcommand{\arraystretch}{1.02}
	\setlength{\aboverulesep}{0.25ex}
	\setlength{\belowrulesep}{0.25ex}
	
	\begin{tabularx}{\columnwidth}{
			@{}>{\raggedright\arraybackslash}p{0.9cm}
			*{4}{>{\centering\arraybackslash}X}
			>{\centering\arraybackslash}p{1.10cm}
			>{\centering\arraybackslash}p{1.25cm}@{}
		}
		\toprule
		
		\multirow{2}{*}[-0.7pt]{\boldmath$\alpha$}
		& \multicolumn{4}{c}{\textbf{Success Rate (\%)}}
		& \multicolumn{2}{c}{\textbf{Average}}
		\\[-1.5pt]
		
		\cmidrule(lr){2-5}
		\cmidrule(l){6-7}
		
		& \textbf{Spatial}
		& \textbf{Object}
		& \textbf{Goal}
		& \textbf{Long}
		& \textbf{SR (\%)}
		& \textbf{Speedup}
		\\[-1.0pt]
		
		\midrule
		
		6
		& 99.6 & 98.4 & 96.8 & 92.0
		& 96.70 & 1.478$\times$ \\
		
		8
		& 99.4 & 99.0 & 97.2 & 92.6
		& 97.05 & 1.476$\times$ \\
		
		\rowcolor{blue!7}
		\textbf{10}
		& 99.2 & 99.2 & 97.8 & 93.6
		& 97.45 & 1.473$\times$ \\
		
		12
		& 99.2 & 99.2 & 97.8 & 93.4
		& 97.40 & 1.472$\times$ \\
		
		15
		& 99.4 & 99.2 & 97.6 & 92.8
		& 97.25 & 1.471$\times$ \\
		
		\bottomrule
	\end{tabularx}
	\endgroup
\end{table}

\subsection{Qualitative Visualization}
\label{sec:qualitative_visualization}

\begin{figure}[t]
	\centering
	\includegraphics[width=\columnwidth]
	{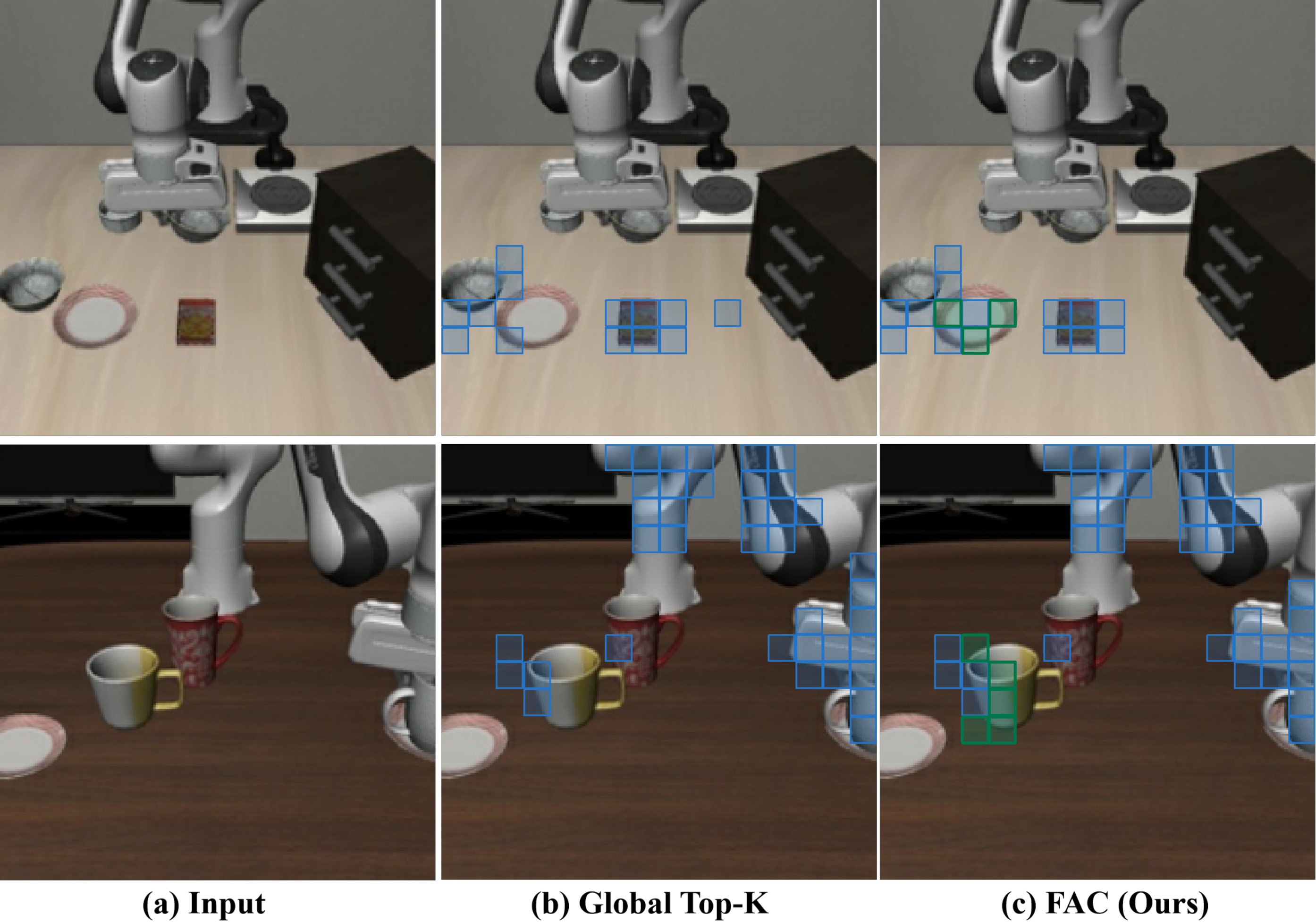}
\caption{Qualitative token selection on two LIBERO tasks: bowl-on-plate (top) and two-mug placement (bottom). Columns show the input, Global Top-$k$, and FAC.
	Blue and green boxes denote global core and compensation tokens, respectively. Only the primary view is shown. Both methods use the same two-view token budget.}
	\label{fig:token_visualization}
\end{figure}

Figure~\ref{fig:token_visualization} compares the visual tokens retained by Global Top-$k$ and FAC on two LIBERO tasks. FAC preserves a globally important token core while selecting complementary tokens around the target plate in bowl placement and the yellow-and-white mug in two-mug placement, highlighting its ability to retain manipulation-relevant visual evidence overlooked by global selection.

\subsection{Inference Efficiency Analysis}
\label{sec:inference_efficiency}
\begin{figure}[t]
	\centering
	\includegraphics[width=\columnwidth]
	{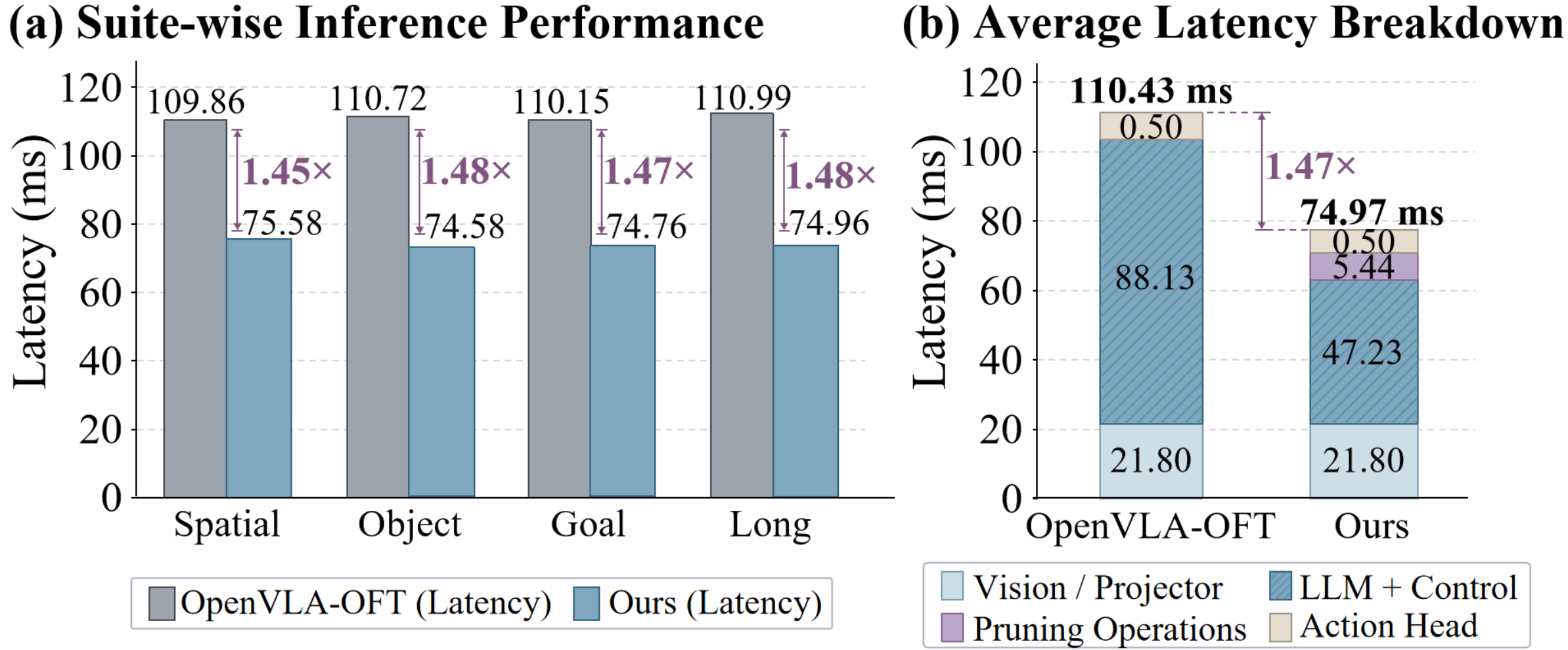}	
	\caption{Inference efficiency analysis on
		LIBERO. (a) End-to-end inference latency
		and speedup across four task suites.
		(b) Average latency breakdown across
		inference stages.}
	\label{fig:latency_analysis}
\end{figure}

\noindent\textbf{End-to-End Inference Latency.}
Figure~\ref{fig:latency_analysis}(a) compares the end-to-end inference latency of OpenVLA-OFT and HorizonPrune across four LIBERO task suites. Across all four suites, HorizonPrune reduces average inference latency from 109.86--110.99 ms to 74.58--75.58 ms, achieving consistent speedups of $1.45\times$--$1.48\times$.

\noindent\textbf{Latency Breakdown.}
Figure~\ref{fig:latency_analysis}(b) shows that average end-to-end latency decreases from 110.43 to 74.97 ms, yielding a $1.473\times$ speedup. The combined latency of the large language model (LLM) and control components decreases from 88.13 to 47.23 ms, while vision/projector and action-head latencies remain unchanged. The 40.90 ms reduction in LLM-and-control latency offsets the 5.44 ms pruning overhead, resulting in a net latency reduction of 35.46 ms.
\begin{figure}[t]
	\centering
	\includegraphics[width=\columnwidth]
	{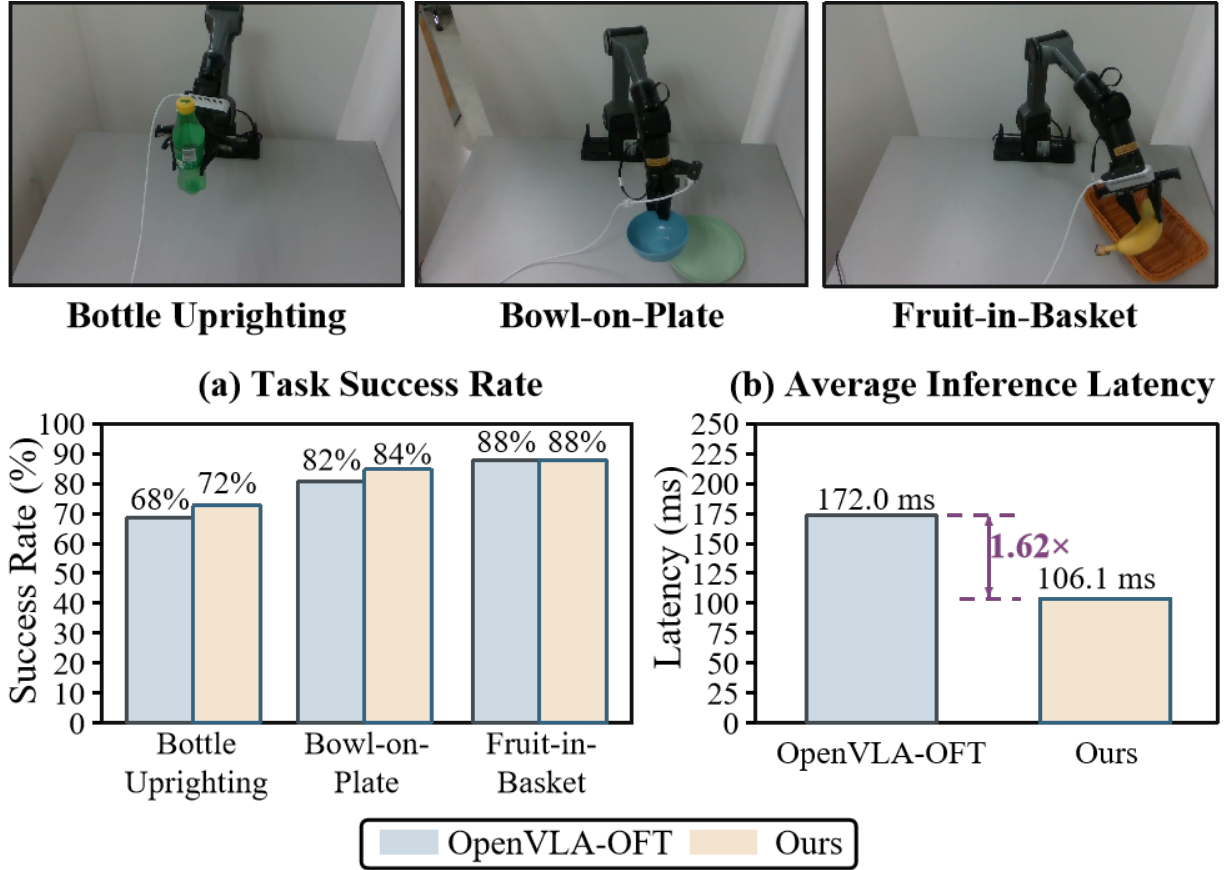}
\caption{Real-world evaluation.
	Top: Bottle Uprighting, Bowl-on-Plate, and Fruit-in-Basket.
	Bottom: (a) task success rate and (b) average policy inference latency for OpenVLA-OFT and HorizonPrune.}
	\label{fig:real_world}
\end{figure}

\subsection{Real-World Evaluation}
\label{sec:real_world_evaluation}
\noindent\textbf{Training and Evaluation Settings.}
We evaluate HorizonPrune on three real-world
manipulation tasks using an AgileX Piper
6-DoF robot equipped with a parallel-jaw
gripper and two Intel RealSense D435i RGB
cameras providing wrist-mounted and
third-person views. The tasks are Bottle
Uprighting, Bowl-on-Plate, and Fruit-in-Basket.
We fine-tune OpenVLA-OFT using 100 expert
demonstrations per task and apply HorizonPrune
without additional training. Both training
and inference are performed on a single
NVIDIA A800 GPU. Each task is evaluated
over 50 trials with randomized object positions.

\noindent\textbf{Real-World Performance.}
As shown in Fig.~\ref{fig:real_world}(a), HorizonPrune improves success rates on
Bottle Uprighting and Bowl-on-Plate by 4.0 and 2.0 percentage points, respectively, while matching the performance of unpruned OpenVLA-OFT on Fruit-in-Basket. In addition, it reduces average policy inference latency from 172.0 ms to 106.1 ms, achieving a $1.62\times$ speedup (Fig.~\ref{fig:real_world}(b)).


\section{Conclusion}
\label{sec:conclusion}
In this work, we present HorizonPrune, a training-free framework for horizon-resolved visual token pruning in action-chunk VLAs. Rather than relying solely on global token relevance, HorizonPrune explicitly accounts for the visual requirements of individual future action steps under a shared retention budget. Specifically, FAC combines global token importance with future-step coverage compensation, while RGCR mitigates premature candidate loss and CFER revalidates historical visual evidence across frames. Experiments on LIBERO and SimplerEnv demonstrate improved task success and faster inference, with real-world evaluations further confirming its effectiveness in robotic manipulation.

{
    \small
    \bibliographystyle{ieeenat_fullname}
    \bibliography{main}
}
\end{document}